\documentclass[sigconf]{acmart}
\usepackage{latexml}

\DeclareMathOperator*{\argmax}{arg\,max}
\copyrightyear{2026}
\acmYear{2026}
\setcopyright{cc}
\setcctype{by}
\acmConference[CIKM '26]{Proceedings of the 35th ACM International Conference on Information and Knowledge Management}{November 07--11, 2026}{Rome, Italy}
\acmBooktitle{Proceedings of the 35th ACM International Conference on Information and Knowledge Management (CIKM '26), November 07--11, 2026, Rome, Italy}
\acmDOI{10.1145/3799682.3840160}
\acmISBN{979-8-4007-2539-5/2026/11}

\title{Next-Generation ETA Prediction: Uncertainty-Aware Probabilistic Multi-Task Modeling for On-Demand Delivery}

\author{Chi Zhang}
\authornote{Equal contribution.}
\email{chi.zhang@doordash.com}

\author{Pierre Counathe}
\iflatexml\authornote{Equal contribution.}\else\authornotemark[1]\fi
\authornote{Corresponding author.}
\email{pierre.counathe@doordash.com}

\author{Jaydeep Thik}
\iflatexml\authornote{Equal contribution.}\else\authornotemark[1]\fi
\email{jaydeep.thik@doordash.com}

\author{Jason Kim}
\iflatexml\authornote{Equal contribution.}\else\authornotemark[1]\fi
\email{jason.kim@doordash.com}

\author{Ziqi Jiang}
\iflatexml\authornote{Equal contribution.}\else\authornotemark[1]\fi
\email{ziqi.jiang@doordash.com}

\affiliation{%
  \institution{DoorDash}
  \city{San Francisco}
  \state{CA}
  \country{USA}
}

\author{Jie Qin}
\email{jie.qin@doordash.com}

\author{Wesley Cheung}
\email{wesley.cheung@doordash.com}

\author{Wen Ge}
\email{wen.ge@doordash.com}

\author{Bailey Kobuke}
\email{bailey.kobuke@doordash.com}

\author{Lewis Warne}
\email{lewis.warne@doordash.com}

\affiliation{%
  \institution{DoorDash}
  \city{San Francisco}
  \state{CA}
  \country{USA}
}

\author{Michael Polino}
\email{michael.polino@doordash.com}

\author{Jianzhe Luo}
\email{jianzhe.luo@doordash.com}

\author{Pradeep Varma}
\email{pradeep.varma@doordash.com}

\author{Sifeng Lin}
\email{sifeng@doordash.com}

\author{Gayatri Iyengar}
\email{gayatri.iyengar@doordash.com}

\affiliation{%
  \institution{DoorDash}
  \city{San Francisco}
  \state{CA}
  \country{USA}
}

\renewcommand{\shortauthors}{Chi Zhang et al.}

\begin{abstract}
Accurate estimated time of arrival (ETA) prediction is central to on-demand delivery platforms, yet it must operate under rapid distribution shifts, heterogeneous geographies, merchant partners, and consumers, as well as long-tailed operational edge cases. At marketplace scale, ETAs represent a promise, where even small errors can compound into substantial impacts on consumer experience and operational efficiency.

We present DoorDash's next-generation ETA system, built on four contributions. First, a Feature-wise Linear Modulation (FiLM) based Base Model supporting point and probabilistic output heads. Second, a multi-task architecture that jointly produces consistent ETAs across surfaces and geographies. Third, we cast consumer-facing ETA window generation as a constrained optimization problem and decompose it into a two-layer architecture that separates accuracy-focused modeling from business-aware policy. Fourth, we pair probabilistic Base Models with an uncertainty-aware Decision Layer policy.

The system is deployed in production at DoorDash’s global marketplace scale and validated through large-scale online A/B experiments. Against our historical tree-based baseline, the deployed Base Model iterations reduce prediction mean absolute error by 34.6\%, improve on-time accuracy by 19.9\%, and improve ETA consistency by 37.6\%, accompanied by material annual improvements in Gross Order Value. Layering the uncertainty-aware Decision Layer policy on top raises the error reduction to 35.0\% and the on-time-accuracy gain to 20.9\% in shadow deployment; online A/B validation of that policy is the next step in its rollout.

\end{abstract}

\ccsdesc[500]{Computing methodologies~Neural networks}
\ccsdesc[500]{Computing methodologies~Multi-task learning}
\ccsdesc[500]{Mathematics of computing~Probabilistic algorithms}

\keywords{On-demand Delivery, ETA Prediction, Marketplace Optimization, Multi-task Learning, Probabilistic Modeling, Deep Learning in Production}

\begin{document}
\maketitle

\section{Introduction}

\begin{figure}[t]
\centering
\includegraphics[width=\columnwidth]{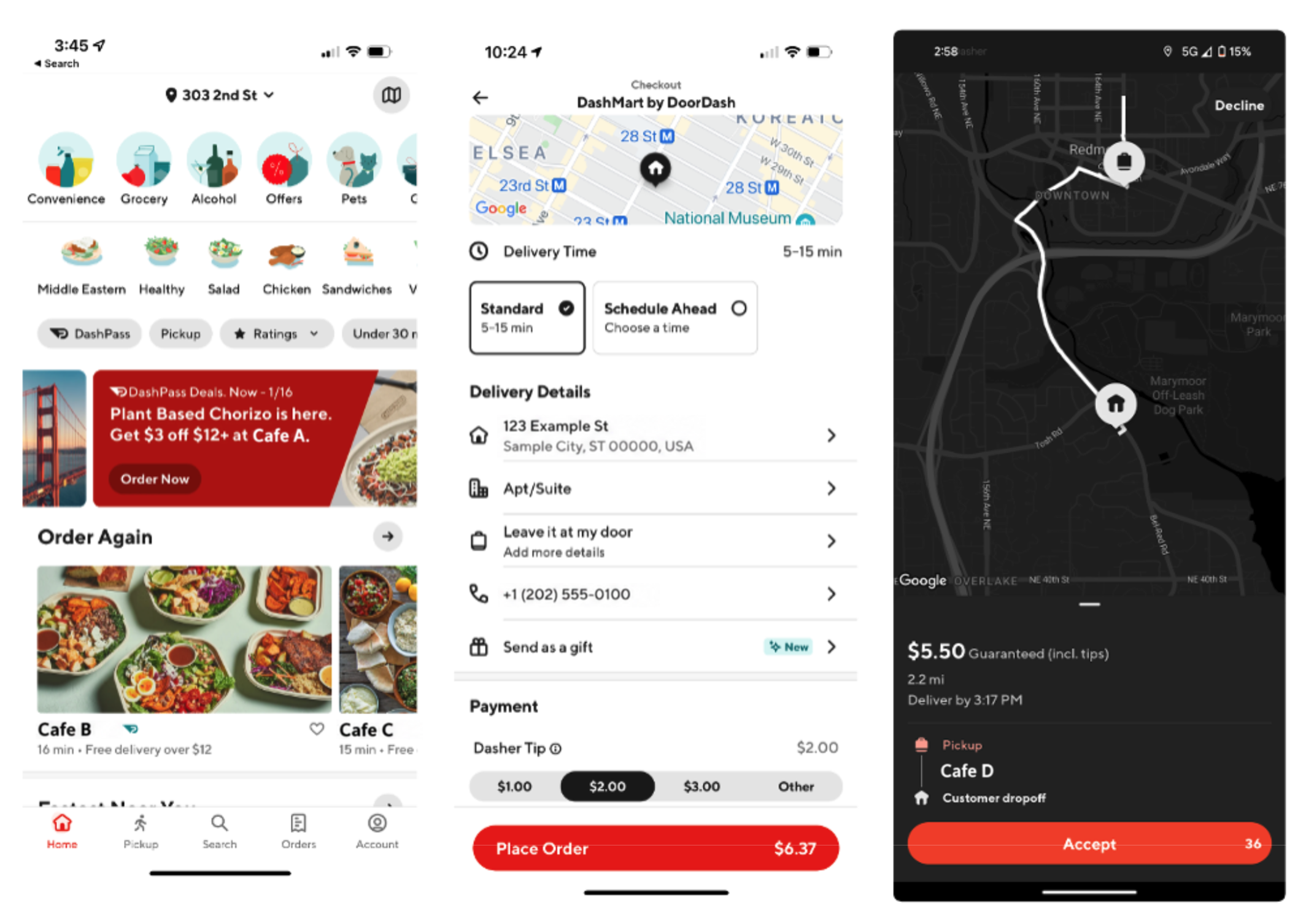}
\Description{Three smartphone screenshots showing DoorDash application interfaces: the consumer explore page displays estimated delivery time windows, the checkout page shows ETA windows with upper and lower bounds, and the Dasher acceptance screen presents delivery time estimates for drivers.}
\caption{Left to right: (a) Consumer app Explore page point ETA. (b) Consumer app checkout page ETA window. (c) Dasher app accept modal point ETA.}
\label{fig:app}
\end{figure}

Accurate estimated time of arrival (ETA) predictions are a cornerstone of operational efficiency and consumer trust. ETAs at DoorDash represent a promise of when an order will arrive, surfaced to consumers as point estimates on the Explore page, windows at checkout, and countdowns after the order is placed (Figure~\ref{fig:app}). At DoorDash’s scale (over two billion annual orders), small errors compound into measurable impacts on conversion, cancellations, refunds, and cost-to-serve; conversely, reliable ETAs improve on-time arrivals, reduce abandonment, and enable smarter dispatching that lowers idle time and deadhead miles.

Historically, DoorDash relied on tree-based ensemble models to predict ETAs \cite{lu2021longtail}. These models provided strong baselines and good interpretability, but struggled with long-tailed delivery-time distributions (see Figure~\ref{fig:shift-coverage}), feature sparsity, and distribution shifts. They tended to under-express variance, making them sensitive to rare or emerging scenarios and prone to error propagation when upstream components were misestimated. In addition, they lacked the ability to ingest richer feature representations such as embeddings and time-series features, and did not natively support multi-task learning. As a result, separate models were trained and maintained for different business use cases, creating significant maintenance overhead and inconsistency across predictions.

These limitations motivated our transition to a deep learning architecture, whose key novelties are:
\begin{itemize}
\item A Feature-wise Linear Modulation (FiLM) based neural network with rich feature representations, enabling accurate predictions, compatible with both point and probabilistic predictions;
\item A multi-task architecture that ensures consistent ETA predictions and supports transfer learning across multiple ETA modalities;
\item A formulation of the consumer-facing ETA generation problem as a constrained optimization problem, decomposed into a two-layer architecture that decouples accuracy from business goals and enables rapid iteration without retraining the deep learning model;
\item The pairing of probabilistic base models with uncertainty-aware policies, which together push the Pareto frontier of the problem outward.
\end{itemize}

\section{Related Work}
ETA prediction is a core problem in instant-delivery and ride-hailing platforms. Prior work spans three directions: production-oriented post-processing systems, route-aware and joint route--time prediction, and service-time and uncertainty modeling.

\paragraph{Production-oriented ETA systems.}
Industrial ETA systems emphasize robustness, low latency, and scalability. A common design pattern is post-processing or residual correction over planner-generated estimates: Uber's DeeprETA~\cite{hu2022deepreta} combines routing features, multi-resolution spatial embeddings, and business-aligned loss functions under strict serving constraints, while DiDi's CompactETA~\cite{fu2020compacteta} achieves microsecond-level inference at billion-query scale through system-level optimizations.

\paragraph{Route-aware and joint route--time prediction.}
For multi-stop delivery, recent work explicitly models routing behavior alongside arrival time. FDNet~\cite{gao2021fdnet} jointly predicts routes and ETAs using sequence and graph representations; DeepRoute~\cite{wen2021deeproute} and DeepRoute+~\cite{wen2022deeprouteplus} learn Dashers' spatial--temporal preferences from historical trajectories; and ILRoute~\cite{feng2023ilroute} and DRL4Route~\cite{mao2023drl4route} recover routing strategies via imitation and reinforcement learning. Many of these route decoders build on pointer-based sequence architectures~\cite{vinyals2015pointer}.

\paragraph{Service-time and uncertainty modeling.}
Service time at pickup and drop-off is a dominant source of error in short-horizon delivery: MetaSTP~\cite{ruan2022metastp} tackles this with spatial meta-learning, and M2G4RTP~\cite{cai2023m2g4rtp} bridges route-level and segment-level modeling through a multi-level multi-task graph. Probabilistic forecasting methods such as DeepAR~\cite{salinas2020deepar} motivate uncertainty-aware ETA prediction for risk-sensitive decisions. Wen et al.~\cite{wen2024survey} survey this space and flag open challenges in uncertainty quantification and scalable joint optimization. Our work builds on these by combining production-aware design with uncertainty-driven decision policies.

\section{Problem Setting}\label{sec:problem-setting}

In this work, we focus primarily on the checkout ETA, which serves as a service-level commitment made to the consumer, and secondarily on the explore ETA. Beyond shaping the consumer's decision to place and retain an order, the ETA is consumed throughout the order lifecycle by internal operational systems (e.g., assignment), which treat it as a commitment DoorDash made to the consumer and make real-time matching decisions accordingly.

As a result, ETA accuracy directly affects both consumer-facing experience and core marketplace operations, making ETA a foundational signal across the DoorDash platform.

\subsection{Problem formulation}
Formally, each order is represented by a feature vector $\mathbf{x}$ that captures the order, consumer, and marketplace context observable at prediction time, with heterogeneous features such as dense numerical signals, categorical embeddings, and temporal sequence features (feature taxonomy is provided in Appendix~\ref{app:features}).
Our goal is to learn two functions that map $\mathbf{x}$ to (i) a cart-agnostic point explore ETA and (ii) a cart-informed checkout ETA window that communicates uncertainty.

\subsection{Core metrics and objectives}\label{sec:metrics}
In production, ETA quality is primarily evaluated using outcome-based metrics that reflect consumer experience and platform performance.
\paragraph{On-Time Accuracy (OTA)}
The fraction of orders whose realized delivery time falls within the checkout ETA window. OTA serves as the primary evaluation metric for ETA quality, as it reflects the accuracy and trustworthiness of predictions.
\paragraph{Lateness and Severe Lateness (SL)}
Respectively, the proportion of orders whose realized delivery time exceeds the upper bound of the ETA window, and exceeds it by more than a fixed threshold. These events are strongly associated with negative downstream outcomes (consumer dissatisfaction, cancellations, refunds/credits, and retention impacts). Minimizing SL rate enables the platform to provide higher-quality delivery experiences to consumers.

\paragraph{Earliness}
The proportion of orders whose realized delivery time falls before the lower bound of the ETA window. High earliness reflects overprediction: conservatively long ETAs erode conversion.
\paragraph{Out-of-The-Window (OTW)}
The proportion of deliveries for which the point explore ETA falls outside the checkout ETA window. It captures both bait-and-switch (explore underpromises versus checkout) and conversion loss (explore overpromises versus a tighter checkout window).

Optimizing OTA involves inherent trade-offs. Lower ETAs signal faster delivery and lift conversion but raise lateness risk; longer ETAs are safer and enable batching but reduce conversion and degrade food quality. Window width imposes a similar tension: wider windows mechanically raise OTA but deter order placement, while tighter windows sharpen checkout at the cost of accuracy.
\subsection{Challenges}
Delivery execution unfolds across sequential stages (food preparation, dasher assignment, pickup, last-mile), each influenced by heterogeneous factors: marketplace supply--demand, merchant-specific preparation, traffic, weather, and fine-grained spatial--temporal dynamics. Delivery patterns also exhibit strong regional, seasonal, and non-stationary variation. Beyond modeling, the system must keep ETAs consistent across product surfaces, flexibly adjust trade-offs across business lines, and adapt quickly to shifts in supply, demand, and business policy. Together these challenges place constraints on our system design.

\section{ETA System Overview}

\begin{figure}[t]
  \centering
  \includegraphics[width=\columnwidth]{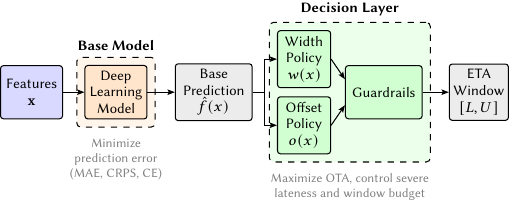}
  \Description{Two-layer ETA system architecture, drawn as two rows. The top row runs left to right: features feed a deep learning Base Model, which produces a base prediction. The bottom row runs right to left: the base prediction feeds a width policy and an offset policy, whose outputs pass through guardrails to produce a consumer-facing ETA window.}
  \caption{Two-layer ETA system architecture.}
  \label{fig:system_overview}
\end{figure}

To meet the objectives defined in Section~\ref{sec:metrics} in an accuracy-first way, we adopt the two-layer system architecture shown in Figure~\ref{fig:system_overview}.

\subsection{Base Model}
The Base Model is a deep learning model whose sole objective is predictive accuracy on the ETA task. It supports point, probabilistic, and classification output heads, each trained with the loss appropriate to its parameterization (Section~\ref{sec:output-heads}). As a multi-task model, it dedicates a separate head to each business line and geographic region (a country or group of countries).

\subsection{Decision layer}
The Decision Layer serves two functions: (i) converting the model’s predictions into checkout ETA windows,
and (ii) handling the trade-off between business goals and accuracy. For each order, the decision layer determines the width of the window, and any potential offset from the predicted median. It also implements guardrails to ensure realistic ETA estimations are shown to the consumers.
The clear distinction between the Base Model and the Decision Layer's responsibilities enables rapid iteration on business goals without the need to retrain the core deep learning model, and allows different business lines or geographic regions to be served with customized policies, each responding to their own business constraints.

\subsection{ETA Window Optimization}
When evaluating checkout ETAs, OTA is the primary target we want to maximize, while controlling for Severe Lateness and window size, as measures of long-tail risk and of the uncertainty conveyed to the consumer. We formulate the ETA window generation process as a constrained resource allocation problem. Let $\mathcal{D}=\{(x_i,y_i)\}_{i=1}^n$ be a validation set of completed deliveries, where $x_i$ denotes the feature vector and $y_i$ the delivery duration label. We define $W_{\text{budget}}$, $\delta_{\text{SL}}$ and $\tau_{\text{SL}}$, respectively the target average window size, the severe lateness threshold and the severe lateness acceptable rate. These are set according to product requirements and operational constraints. Let $\hat{f}(x_i)$ represent the output of the Base Model, and $\pi$ a policy that maps this output to an ETA window $[L_i, U_i] = \pi(\hat{f}(x_i))$. Formally, the problem can be written as a constrained optimization problem:
\begin{equation}
\label{eq:ota-optimization}
\begin{aligned}
\max_{\hat{f},\pi} \quad & \frac{1}{n}\sum_{i=1}^n \mathbf{1}\{y_i \in [L_i, U_i]\} \\
\text{s.t.} \quad & \frac{1}{n}\sum_{i=1}^n |U_i - L_i| = W_{\text{budget}}, \\
& \frac{1}{n}\sum_{i=1}^n \mathbf{1}\{y_i > U_i + \delta_{\text{SL}}\} \le \tau_{\text{SL}}.
\end{aligned}
\end{equation}

\begin{figure}[t]
  \centering
  \includegraphics[width=\columnwidth]{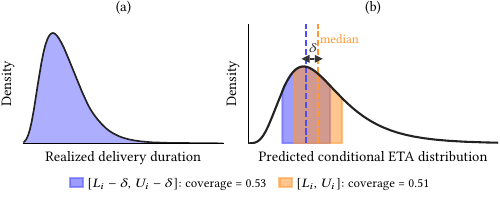}
  \Description{Two panels. Panel (a) is a kernel density estimate of realized delivery durations, showing a right-skewed, heavy-tailed distribution. Panel (b) shows a predicted conditional ETA distribution with two candidate windows of equal width: the window centred on the predicted median, and the same window shifted earlier by delta. The shifted window covers more probability mass but leaves less margin above its upper bound.}
  \caption{(a) Distribution of training labels. (b) Illustration of the coverage vs.\ severe-lateness trade-off at the delivery level.}
  \label{fig:shift-coverage}
\end{figure}

The distribution of realized delivery durations is right-skewed and heavy-tailed (see Figure~\ref{fig:shift-coverage}), making this optimization problem non-trivial. At a given $W_{\text{budget}}$, coverage and tail-risk are competing objectives. Given an interval $I_i = [L_i, U_i]$ centered around the predicted duration median, shifting the window midpoint to a lower value $I'_i = [L_i - \delta, U_i - \delta]$, $\delta > 0$, increases coverage probability as the interval midpoint gets closer to the distribution mode, but simultaneously increases the probability of severe lateness as the upper bound decreases. The objective of the Decision Layer is to navigate the Pareto frontier of this optimization problem.

\section{Base Model}

\subsection{Feature encoding and latent projection}
The architecture ingests heterogeneous tabular data comprising dense numeric attributes ($x_{\text{dense}}$), high-cardinality sparse categorical features ($x_{\text{sparse}}$), and sequential time-series data ($x_{\text{seq}}$); feature taxonomy is provided in Appendix~\ref{app:features}. Dense features are projected through a learnable MLP. Sparse categorical embeddings undergo normalization to stabilize variance, while the time-series inputs are normalized and reshaped to preserve temporal order. These operations result in a unified latent interface that serves as the foundation for the subsequent parallel processing modules.

\subsection{Parallel multi-stream interaction learning}
The backbone employs three parallel branches:
\begin{itemize}
  \item \textbf{Deep branch (DeepNet):} concatenates encoded dense, sparse, and time-series streams and passes them through an MLP to learn high-order nonlinear interactions.
  \item \textbf{Cross branch (CrossNet):}  This branch operates specifically on the sparse categorical features. It utilizes a multi-layer Cross Network augmented with a low-rank approximation. This structure explicitly models bounded-degree feature crosses, effectively learning vector-wise interactions of the sparse signal, independent of the deep component.

  \item \textbf{Temporal branch:} Running in parallel with the CrossNet, this module focuses exclusively on sequential features ($x_{\text{seq}}$). Time series data is augmented with learnable positional embeddings to encode order, followed by a stack of shared 1D convolutions. This convolutional approach extracts local temporal patterns and trends. To summarize the sequence into a fixed-length vector, we apply global average pooling and global max pooling. The concatenated results form the compact temporal summary vector $v_{\text{seq}}$.
\end{itemize}

\subsection{Conditional modulation and inference}
The final stage of the Base Model involves a fusion mechanism utilizing Feature-wise Linear Modulation (FiLM) \cite{perez2018film}. Rather than simple concatenation, we employ a conditional computation approach where the model dynamically re-weights intermediate feature representations based on context. The FiLM generator network ingests a context vector ${z}$ composed of the encoded dense features, the processed output of the Cross Branch, and the temporal summary $v_{\text{seq}}$ and produces feature-wise learned scale and shift parameters.

For $i^{th}$ feature index in $z$ the modulated output $h_i$ is given by:
\begin{equation}
\text{FiLM}(h_i \mid \mathbf{z}) = \gamma_i(\mathbf{z}) \cdot h_i + \beta_i(\mathbf{z}).
\end{equation}

\begin{figure}[t]
    \centering
    \includegraphics[width=\columnwidth]{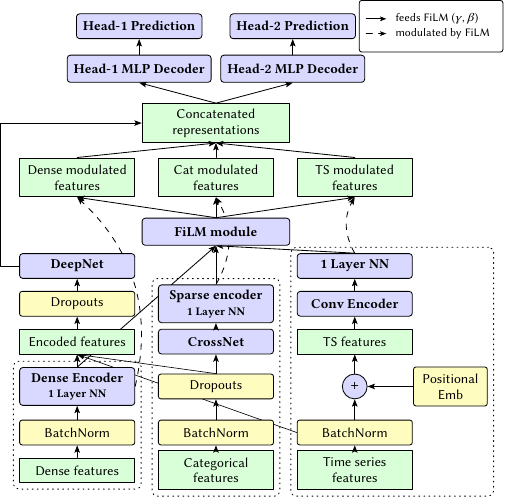}
    \Description{Neural network architecture diagram showing three parallel branches: a dense branch with BatchNorm and encoder, a categorical branch with CrossNet and sparse encoder, and a time-series branch with positional embeddings and conv encoder. Features are fused via FiLM modulation and passed through an MLP decoder to produce predictions.}
    \caption{Base Model architecture.}
    \label{fig:base_model}
\end{figure}

The DeepNet output is concatenated with FiLM-modulated representations and passed through a final regression head with Softplus activation to ensure non-negative outputs, as shown in Figure~\ref{fig:base_model}.

\subsection{Multi-task learning}
We introduce multiple MLP decoders after the FiLM module, enabling different ETA prediction tasks to interact and inform one another.

Our prediction scenarios span a wide range of delivery types and consumer touchpoints, each with distinct delivery dynamics. Historically, this diversity required multiple specialized models, each finely tuned to a specific scenario. This resulted in a complex and cumbersome model ecosystem that was difficult to maintain, often leading to inconsistencies across predictions and the need for hard constraints (e.g., ensuring pickup time prediction does not exceed dropoff time prediction).

Our new multi-task (MT) modeling approach directly addresses these challenges. By consolidating ETA prediction across delivery types and consumer touchpoints into a single, adaptable framework, we achieve improved scalability, stronger consistency, and long-term maintainability, without sacrificing accuracy.

\subsection{Output parameterizations}
\label{sec:output-heads}

The Base Model encoder produces a delivery representation vector that is passed to one of three output sub-heads, each suited to different downstream decision layers.

\paragraph{Point estimate} A fully connected layer with Softplus activation outputs a single scalar $\hat{y}$, trained with mean absolute error. This is the simplest parameterization but provides no explicit uncertainty information.
\paragraph{Quantile function} Applies a cumulative sum over an array of softplus-activated outputs to guarantee a monotonically increasing quantile function $\hat{F}^{-1}$ as proposed by Meituan ~\cite{gao2022foodprep}. This sub-head is combined with the continuous ranked probability score loss~\cite{matheson1976crps} and models the full predictive distribution and outputs $n$ quantile estimates $[\hat{q}_{\tau_1}, \ldots, \hat{q}_{\tau_n}]$ at specified probability levels.
 \paragraph{Classification} Softmax-activated logits output a probability distribution $[\hat{p}_{c_1}, \ldots, \hat{p}_{c_n}]$ over discrete duration bins, trained with cross-entropy loss. To account for regression error magnitude, we also evaluate a hybrid loss: $\mathcal{L}_{\text{CE-MAE}} = \lambda \mathcal{L}_{\text{CE}} + (1-\lambda) \mathcal{L}_{\text{MAE}}$.

The optimization setup and module-level configuration of the Base Model are summarized in Appendix~\ref{app:hyperparams}.

\section{Decision Layer Policies}

We introduce below two Decision Layer policy classes. We show that, conditional on a fixed Base Model, the solution to Equation~\ref{eq:ota-optimization} reduces to a Decision Layer form: expressing Equation~\ref{eq:ota-optimization} as a population-level Lagrangian and applying the tower property to its expectations reduces the program to a pointwise subproblem per delivery:
\begin{equation}
\label{eq:pointwise-subproblem}
\begin{aligned}
{[L^\star(x), U^\star(x)]} = \argmax_{L,\,U}\, \Big[\, & \Pr(y \in [L, U] \mid x) - \lambda\,(U - L) \\
& - \mu\,\Pr(y > U + \delta_{\text{SL}} \mid x) \,\Big],
\end{aligned}
\end{equation}
where $\lambda \in \mathbb{R}$ and $\mu \geq 0$ are shadow prices for the two constraints. The optimal interval $[L^\star(x), U^\star(x)]$ depends on $x$ only, as it depends on the rest of the data through the shadow prices alone: the solution to Equation~\ref{eq:ota-optimization} is a Decision Layer.

\subsection{3-bucket policy}
The 3-bucket policy is our baseline Decision Layer. It is based on the observation of data heteroskedasticity: label variance increases with longer realized delivery durations, and thus with longer model predictions. The policy increases window size as the predicted median increases, as a proxy for model uncertainty.

Concretely, deliveries are partitioned into $K=3$ buckets based on their predicted durations. Each bucket $b \in \{1, 2, 3\}$ is assigned a fixed window width $w_b$ and offset $o_b$; in practice, $w_1 = 10$, $w_2 = 12$, and $w_3 = 15$ minutes.

The policy parameters $(o_b)_{b=1}^{3}$ and $(t_b)_{b=1}^{3}$ are fit on a validation dataset via grid search according to Equation~\eqref{eq:ota-optimization}. The final interval is:
\begin{equation}
\label{eq:bucketed-policy}
\pi(\hat{f}(x_i)) = \left[\hat{f}(x_i) + o_{B(x_i)} \pm \frac{w_{B(x_i)}}{2}\right]
\end{equation}
where
\[
B(x_i) = \begin{cases}
1 & \text{if } \hat{f}(x_i) \le t_1, \\
2 & \text{if } t_1 < \hat{f}(x_i) \le t_2, \\
3 & \text{if } \hat{f}(x_i) > t_2.
\end{cases}
\]

\subsection{Uncertainty-aware policy}
The 3-bucket policy uses predicted duration as a proxy for uncertainty. We instead define a continuous policy that consumes an uncertainty estimate (e.g., interquartile range) from probabilistic Base Models. This offers two advantages: (i) a continuous window-size range expands the feasible set of Equation~\ref{eq:ota-optimization}, and (ii) any improvement in Base Model uncertainty quality directly translates to a better policy.

Let $\hat{f}(x_i)$ be the predicted distribution, $M(\hat{f}(x_i))$ its median, $u(\hat{f}(x_i))$ an uncertainty statistic, and $\phi(\cdot)$ a monotonic transform (winsorization plus log, sqrt, or identity). We learn linear coefficients $a, b, c, d \in \mathbb{R}$ for offset and width:
\begin{equation}
o(x_i) = a + b \cdot \phi(u(\hat{f}(x_i))), \quad w(x_i) = c + d \cdot \phi(u(\hat{f}(x_i))).
\end{equation}
The consumer-facing interval is:
\begin{equation}
\label{eq:uncertainty-policy}
\pi(\hat{f}(x_i)) = \left[M(\hat{f}(x_i)) + o(x_i) \pm \frac{w(x_i)}{2} \right]
\end{equation}

The linear, monotonic class is intentional: monotonicity in $u$ is needed for consumer trust, and the low capacity minimizes overfitting on validation. We fit $(u, \phi, a, b, c, d)$ by grid search per Equation~\ref{eq:ota-optimization}. Window bounds are rounded to the nearest whole minute to match the resolution shown to consumers in the app.

\section{Data and Feature Engineering}

The training data is sourced from historical merchant partner delivery records. We construct our dataset using a rolling window approach to ensure temporal consistency: the training set comprises eight weeks of historical data (hundreds of millions of data points), and we use the following two weeks for validation and testing. Features combine dense signals, sparse embeddings, and real-time temporal series; a detailed taxonomy is provided in Appendix~\ref{app:features}.

\begin{table*}[t]
\caption{Offline ablations.}
\label{tab:base-layer-results}
\centering
\small
\renewcommand{\arraystretch}{1.15}
\begin{tabular}{clllllcl}
\toprule
& \textbf{Encoder} & \textbf{Output head (Loss)} & \textbf{$\Delta$MAE (\%)} & \textbf{U/E Corr.} & \textbf{Policy} & \textbf{$\Delta$OTA (\%)} & \textbf{$\Delta$SL (\%)} \\
\midrule
1 & MLP  & Point estimate (MAE)        & ~~~~(ref.) $\pm$ 0.023\% & 0.247 $\pm$ 0.0009 & Bucketed    & ~~~~(ref.) $\pm$ 0.022\% & ~~~~(ref.) $\pm$ 0.319\% \\
2 & FiLM & Point estimate (MAE)        & $\mathbf{-0.255}$\% $\pm$ 0.017\% & 0.246 $\pm$ 0.0009 & Bucketed    & $+$0.167\% $\pm$ 0.006\% & $-$0.519\% $\pm$ 0.145\% \\
3 & FiLM & Point estimate (MAE)        & $\mathbf{-0.255}$\% $\pm$ 0.017\% & 0.246 $\pm$ 0.0009 & Uncertainty & $+$0.468\% $\pm$ 0.075\% & $-$0.649\% $\pm$ 0.174\% \\
4 & FiLM & Quantile function (CRPS)    & $-$0.229\% $\pm$ 0.040\% & 0.306 $\pm$ 0.0013 & Uncertainty & $+$0.808\% $\pm$ 0.053\% & $-$0.454\% $\pm$ 0.116\% \\
5 & FiLM & Quantile function (S-CRPS)  & $-$0.233\% $\pm$ 0.015\% & 0.306 $\pm$ 0.0009 & Uncertainty & $\mathbf{+0.850}$\% $\pm$ 0.023\% & $-$0.519\% $\pm$ 0.058\% \\
6 & FiLM & Classification (CE)         & $+$0.972\% $\pm$ 0.045\% & $\mathbf{0.311}$ $\pm$ 0.0018 & Uncertainty & $+$0.096\% $\pm$ 0.040\% & $\mathbf{-9.663}$\% $\pm$ 0.928\% \\
7 & FiLM & Classification (CE+MAE)     & $+$0.130\% $\pm$ 0.036\% & 0.308 $\pm$ 0.0009 & Uncertainty & $+$0.763\% $\pm$ 0.025\% & $-$2.724\% $\pm$ 0.522\% \\
\bottomrule
\end{tabular}
\end{table*}

\section{Experimental Results}

We conduct an ablation analysis to isolate the contribution of each system component, using identical train--validation--test splits and feature sets across configurations. Every configuration is trained on 5 seeds; we report means as relative differences against the reference, with standard errors in the same relative units, and inline Welch's two-sample $t$-test $p$-values for pairwise comparisons. Relative differences appear small but, at our marketplace scale (over two billion annual orders), translate into material absolute impact on consumer experience and operational outcomes.

\subsection{Base Model evaluation}
\label{sec:base-layer-eval}

We evaluate Base Models in Table~\ref{tab:base-layer-results} on Mean Absolute Error (MAE) and the Spearman rank correlation between an uncertainty estimate and the prediction error (U/E Correlation). The uncertainty estimate is the interquantile range $q_{hi}-q_{lo}$ tuned on validation for probabilistic models, and the prediction itself for point models.

Replacing the MLP (Multi Layer Perceptron, without Temporal, Cross and Deep branches) encoder with FiLM significantly reduces MAE ($p{<}10^{-4}$). Both quantile heads (rows 4--5) significantly improve MAE over the MLP point estimate ($p{<}10^{-2}$) but are indistinguishable from the FiLM point estimate, confirming the gain comes from the encoder rather than the head; S-CRPS~\cite{gao2022foodprep}, which relaxes the point label to a one-minute range, matches CRPS on accuracy and U/E Correlation while cutting the MAE standard error roughly threefold, indicating that label relaxation stabilizes training. Classification Base Models (rows 6--7) trade accuracy for the strongest uncertainty signal in the table: CE alone significantly increases MAE versus the MLP baseline ($p{<}10^{-5}$), and CE+MAE recovers most of the gap, with a residual penalty that remains significant ($p{\approx}0.02$). As an industrial baseline, DeeprETA~\cite{hu2022deepreta} is optimized for segment-level travel-time correction on top of a routing engine; at checkout no Dasher is assigned and the model must predict end-to-end duration, so its feature quantization and shallow architecture (required by Uber's $\sim$4\,ms p95 budget) underperform our MLP ($+4.7\%$ $\Delta$MAE).

\begin{table}[t]
\caption{S-CRPS Base Model stress test ($\Delta$MAE \%).}
\label{tab:stress-test}
\centering
\footnotesize
\renewcommand{\arraystretch}{1.2}
\setlength{\tabcolsep}{4pt}
\begin{tabular*}{\columnwidth}{@{}l@{\extracolsep{\fill}\hspace{5pt}}lrlrlrlr@{}}
\toprule
\textbf{Group} & \multicolumn{8}{c}{\textbf{Slice: $\Delta$MAE (\%)}} \\
\midrule
Cities          & LA  & 6.02     & NYC   & 17.49 & Sydney   & 19.98 & Toronto & 23.48 \\
Countries       & USA & $-0.52$  & CAN   & 5.98  & AUS      & 14.36 & NZ      & 1.05  \\
Driving Diff.   & Low & $-4.89$  & M-lo  & 0.93  & M-hi     & 2.64  & High    & 1.53  \\
Holidays        & \multicolumn{8}{l}{25.57} \\
\bottomrule
\end{tabular*}
\end{table}

We stress-test the S-CRPS Base Model on four operational axes (Table~\ref{tab:stress-test}). It performs best in the US, where most training data lies, and worst in large cities, where traffic and Dasher--consumer meet-up time in buildings drive variance. Driving difficulty and holidays further degrade accuracy through out-of-distribution shifts. Other Base Models react similarly across these axes.

\subsection{End-to-end system evaluation}
\label{sec:end-to-end-eval}

All policies are fitted on validation per Equation~\ref{eq:ota-optimization}. Realized window budgets drift on a finite held-out set, so we rescale window sizes at test time to equalize the realized budget across policies.\footnote{Policies target the same average window budget $W_{\text{budget}}$ but act per delivery; since OTA depends on the budget and Equation~\ref{eq:ota-optimization} is a constrained program, fair comparison requires controlling for the realized budget.}

\begin{table*}[t]
\caption{Online results across system iterations.}
\label{tab:online-results}
\centering
\small
\renewcommand{\arraystretch}{1.15}
\begin{tabular}{l cc cc cc cc cc }
\toprule
& \multicolumn{2}{c}{\textbf{OTA}} & \multicolumn{2}{c}{\textbf{Severe Lateness}} & \multicolumn{2}{c}{\textbf{Avg. Window}} & \multicolumn{2}{c}{\textbf{OTW}} & \multicolumn{2}{c}{\textbf{MAE (offline)}}\\
\cmidrule(lr){2-3} \cmidrule(lr){4-5} \cmidrule(lr){6-7} \cmidrule(lr){8-9} \cmidrule(lr){10-11}
\textbf{Model Version} & Rel. & Comp. & Rel. & Comp. & Rel. & Comp. & Rel. & Comp. & Rel. & Comp.\\
\midrule
Tree-based model & (ref.) & (ref.) & (ref.) & (ref.) & (ref.) & (ref.) & (ref.) & (ref.) & (ref.) & (ref.) \\
NextGen V0 & +7.7\% & +7.7\% & $-$5.7\% & $-$5.7\% & +5.7\% & +5.7\% & -\textsuperscript{a} & - & -8.6\% & -8.6\% \\
NextGen V1 & +7.6\% & +15.9\% & +9.8\% & +3.6\% & +0.6\% & +6.3\% & -37.6\% & -37.6\% & -25.8\% & -32.1\% \\
NextGen V2 & +2.0\% & +18.2\% & +1.2\% & +4.8\% & $-$0.3\% & +6.0\% & - & -37.6\% & -2.6\% & -33.9\% \\
NextGen V3 & +1.4\% & +19.9\% & $-$1.7\% & +3.0\% & +1.4\% & +7.5\% & - & -37.6\% & -1.1\% & -34.6\% \\
Uncertainty-Aware\textsuperscript{b} & +0.9\% & \textbf{+20.9\%} & +0.7\% & \textbf{+3.7\%} & +0.0\% & +7.5\% & - & \textbf{-37.6\%} & -0.5\% & \textbf{-35.0\%}\\
\bottomrule
\end{tabular}
\par\vspace{6pt}\noindent
\begin{minipage}{\linewidth}
\raggedright\footnotesize
\textsuperscript{a}``-'' indicates no statistically significant difference was observed. \textsuperscript{b}Results from shadow traffic; the A/B experiment is the next step in the staged rollout protocol.
\end{minipage}
\end{table*}

Table~\ref{tab:base-layer-results} isolates the contribution of each component. The FiLM encoder improves OTA over MLP (rows 1 vs.\ 2, $p{<}10^{-2}$, SL within noise), and the uncertainty-aware policy improves OTA over the 3-bucket policy at fixed FiLM Point (rows 2 vs.\ 3, $p{\approx}0.02$, unchanged SL). Pairing FiLM with either quantile head (rows 4--5) further improves OTA over the FiLM Point baseline under the uncertainty-aware policy ($p{<}10^{-2}$ for both); S-CRPS over CRPS cuts the OTA and SL standard errors by over $50\%$, mirroring Section~\ref{sec:base-layer-eval}. Classification heads sit on a distinct point of the OTA--SL frontier: CE (row 6) hinders OTA but yields a large SL reduction ($p{<}10^{-3}$); CE+MAE (row 7) lifts both OTA and SL ($p{\approx}0.01$ each) but trails S-CRPS on OTA ($p{\approx}0.03$). Since Equation~\ref{eq:ota-optimization} maximizes OTA under SL and window-size constraints, our preferred configuration is the S-CRPS Base Model with the uncertainty-aware policy (row 5).

\subsection{Online experimentation}

ETA models are tested online via consumer-randomized A/B experiments to evaluate business metrics before shipping. Each experiment runs for one to three weeks, with the duration set by a power analysis for the target minimum detectable effect, which depends on the number of arms and the granularity of the results needed. All eligible traffic is divided evenly among the arms. Table~\ref{tab:online-results} reports the chronological sequence of Next-Generation (NextGen) experiments that shipped to production, with both relative gains versus the previous version (Rel.) and compounded gains versus the original tree-based baseline (Comp.). Unlike the factorial offline ablations in Table~\ref{tab:base-layer-results}, each row reflects the successor that replaced its predecessor in the live system, intertwining modeling changes with product decisions and feature additions over years.

Moving from the tree-based baseline to NextGen V0 introduces the first deep learning model with richer training data and learned embeddings, lifting OTA alongside a deliberate product decision to widen the consumer-facing window. V0 to V1 adopts a multi-task model that jointly produces the explore and checkout ETAs, replacing the two independently trained models of V0; this eliminates a large source of cross-screen inconsistency between the explore point estimate and the checkout window, substantially reducing OTW. The V1 launch also reflects a product decision to prioritize OTA at the cost of increased SL, with the plan to claw back SL through complementary logistics levers. V1 to V2 adds real-time features, improving OTA at a small SL cost. V2 to V3 introduces the FiLM-encoder Base Model (Figure~\ref{fig:base_model}), lifting OTA and cutting SL at a modest window increase. The Uncertainty-Aware shadow variant deploys the uncertainty-aware policy on top of V3, adding further OTA uplift at a small SL cost and a flat window budget.

\section{End-to-End Productionization}

\begin{figure}[t]
\centering
\includegraphics[width=\columnwidth]{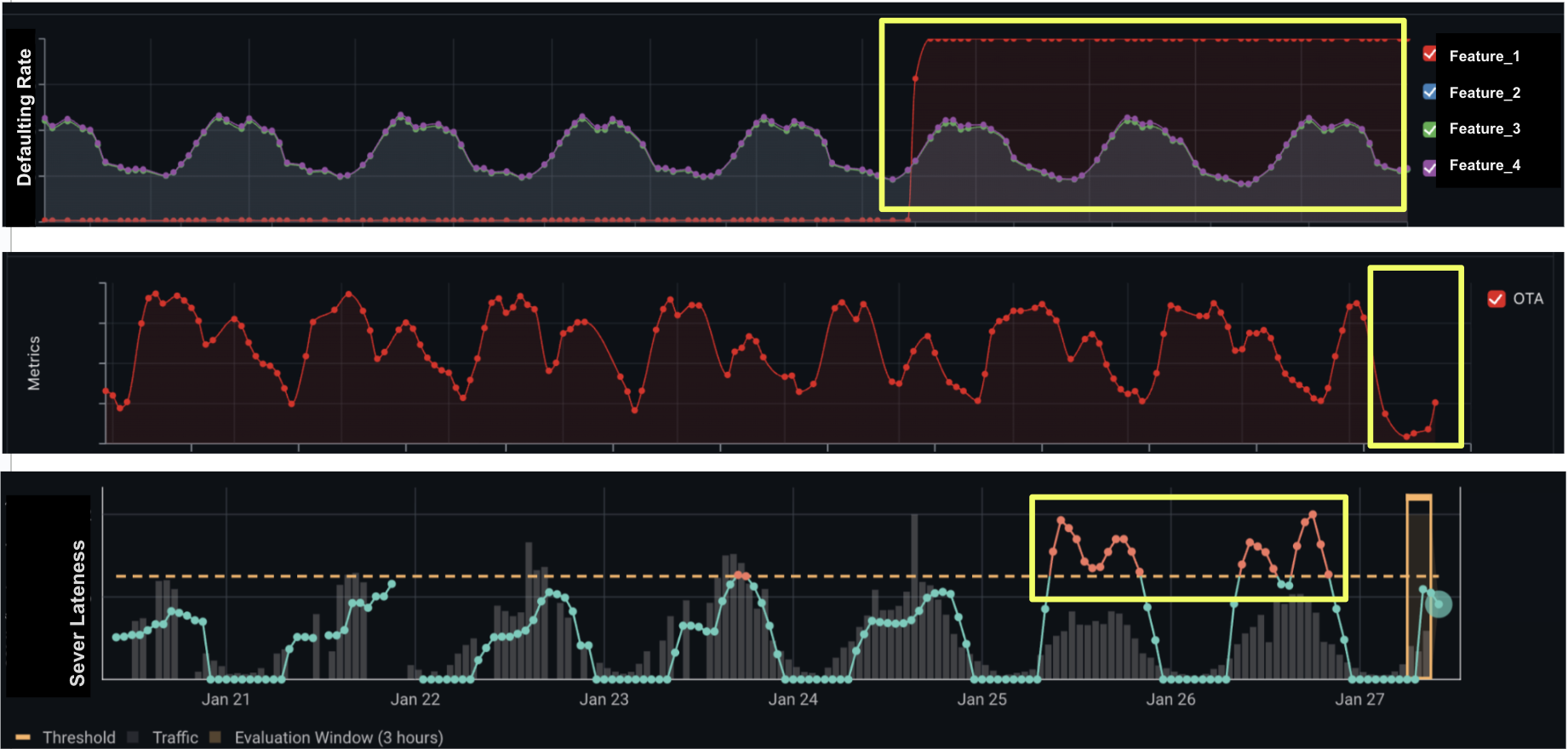}
\Description{Dashboard screenshot displaying real-time monitoring metrics for the ETA prediction system, showing time-series charts tracking feature defaulting rates and key performance indicators to detect data quality issues and model performance drift.}
\caption{Monitoring dashboard.}
\label{fig:monitor}
\end{figure}

\paragraph{Deployment} Once trained and validated offline, ETA models are scripted using PyTorch's TorchScript compilation framework to generate an optimized standalone executable that runs on CPU. The end-to-end inference process has a p999 latency of 45\,ms at peak traffic time, for models of approximately 16M parameters.
\paragraph{Monitoring and Retraining}
An automated retraining pipeline periodically refreshes the model on the latest data to capture emerging trends and label shifts, mitigating natural degradation. Real-time dashboards (Figure~\ref{fig:monitor}) track feature defaulting, model performance, and business-metric anomalies, alerting the on-call engineer when predefined thresholds are breached.

\paragraph{Long-Term Evaluation}
To further validate the robustness of the online experimental results, we conducted long-term holdout groups over periods ranging from three months to one year to assess the sustainability of business metric gains, such as GOV.

\section{Discussion}
This work covers \emph{pre-checkout} ETA prediction (the point explore ETA and the checkout window). Post-checkout updates, such as the live countdown shown after order confirmation, are produced by separate downstream systems. Within this scope, the system predicts from a static snapshot and does not incorporate new information (traffic, merchant readiness, Dasher movement, assignment outcomes) that arrives during fulfillment. Reinforcement learning is a natural extension: framing ETA as a sequential decision problem would let the system update predictions in response to real-time signals and directly optimize long-term OTA, tail lateness, and cancellations.

\section{Conclusion}
\begin{sloppypar}
We presented DoorDash's next-generation ETA system, a production-scale framework that reframes ETA estimation as a constrained optimization problem decomposed into accuracy-focused modeling and business-aware policy. The Base Model combines a FiLM-based encoder with rich dense, sparse, and temporal signals, supporting point and probabilistic outputs; multi-task heads produce consistent ETAs across surfaces and geographies; and an uncertainty-aware Decision Layer policy translates predictive distributions into ETA windows that push the Pareto frontier of the problem outward. Deployed at DoorDash's global scale, the Base Model iterations deliver a 34.6\% relative reduction in ETA error and a 19.9\% increase in on-time accuracy, translating into material gains in Gross Order Value; in shadow deployment the uncertainty-aware policy raises these to 35.0\% and 20.9\%, pending online A/B validation. More broadly, our results highlight how probabilistic forecasting, multi-task learning, and production-oriented system design can be jointly applied to build reliable, adaptable ETA systems for large-scale, real-world marketplaces.
\end{sloppypar}

\appendix

\section{Feature Taxonomy}
\label{app:features}

The ETA Base Model consumes seven families of input features: \emph{temporal} features, which are time-of-day and week-oriented calendar signals (e.g., \texttt{minute\_of\_week}, \texttt{local\_hour}); \emph{order attributes} describing the individual order (e.g., \texttt{subtotal}, \texttt{item\_count}); \emph{supply--demand} features, which are real-time fleet and demand balance signals; \emph{aggregated history}, operational metrics aggregated over 1w to 16w windows (e.g., \texttt{delivery\_seconds}); \emph{real-time history}, sequential signals over the past 30 min at 5-min intervals (e.g., \texttt{dasher\_wait\_time}); \emph{routing signals} obtained from an external mapping service (e.g., \texttt{route\_duration}); and high-cardinality categorical \emph{context identifiers} (e.g., \texttt{store\_id}, \texttt{country\_id}). The training label is the ground-truth delivery duration (\texttt{delivery\_duration}).

\section{Training and Architecture Details}
\label{app:hyperparams}

Values are reported at the order of magnitude that matters for reproducing the methodology; system behavior is robust to small deviations around these settings. We optimize with AdamW for the dense parameters and row-wise Adam for the embedding tables, at learning rates ${\sim}10^{-2}$ (dense) and ${\sim}10^{-3}$ (embeddings), with weight decay ${\sim}10^{-2}$ on the dense parameters, linear warmup over ${\sim}2\text{k}$ steps, batch size ${\sim}10^{4}$, and ${\sim}10$ epochs on 8 GPUs. The Dense and Sparse Encoders are 1-layer MLPs with hidden width ${\sim}100$; CrossNet is a low-rank mixture of depth $3$--$5$ with 4 experts; the Conv Encoder stacks 3 one-dimensional convolutions with ${\sim}10$ channels over series of at most $10$ steps; the FiLM generators are small MLPs (${\sim}10$ hidden units) per branch; DeepNet is a 3-layer MLP of width ${\sim}100$; each per-task head is a 3-layer MLP with hidden width ${\sim}100$; dropout is $0.05$--$0.1$ throughout; and sparse embedding dimensions are $8$--$16$ depending on cardinality.

\balance

\section*{GenAI Usage Disclosure}
GenAI tools were used for editing and improving the text, including grammar and syntax corrections, concision and consistency, as well as for LaTeX formatting, both of the text and of figures and tables.

\end{document}